\documentclass[10pt,twocolumn,letterpaper]{article}

\usepackage[pagenumbers]{cvpr}
\usepackage{booktabs}
\usepackage[dvipsnames]{xcolor}
\usepackage[table]{xcolor}
\newcommand{\up}[1]{\textsubscript{\color{ForestGreen}{+#1}}}
\newcommand{\np}{\phantom{\textsubscript{+0.00}}}
\usepackage{pifont}
\usepackage{graphicx}% To produce the REVIEW version
\usepackage{cuted} %< for strip environment

\usepackage{currfile} %< for \currfilebase macro

\usepackage{caption} %< for "\captionof" commands (teaser)
\definecolor{cvprblue}{rgb}{0.21,0.49,0.74}
\usepackage[pagebackref,breaklinks,colorlinks,allcolors=cvprblue]{hyperref}

\def\confName{CVPR}
\def\confYear{2027}

\title{Graph2Road: Remote Sensing Image Generation in Overpass Scenes Guided by Road Graphs}

\author{
Pan Yin\textsuperscript{*},
Haotong Cai\textsuperscript{*},
Shuai Yang,
Datao Tang,
Yuntao Shou,
Hao Wang,\\
Kaiyu Li,
Cong Zhao,
Xiangyong Cao\textsuperscript{\dag}\\[3pt]
Xi'an Jiaotong University
}

\begin{document}

\twocolumn[{
\renewcommand\twocolumn[1][]{#1}%
\maketitle
\vspace{-12mm}
\begin{center}
  \centering
  \captionsetup{type=figure}
  \includegraphics[width=\linewidth]{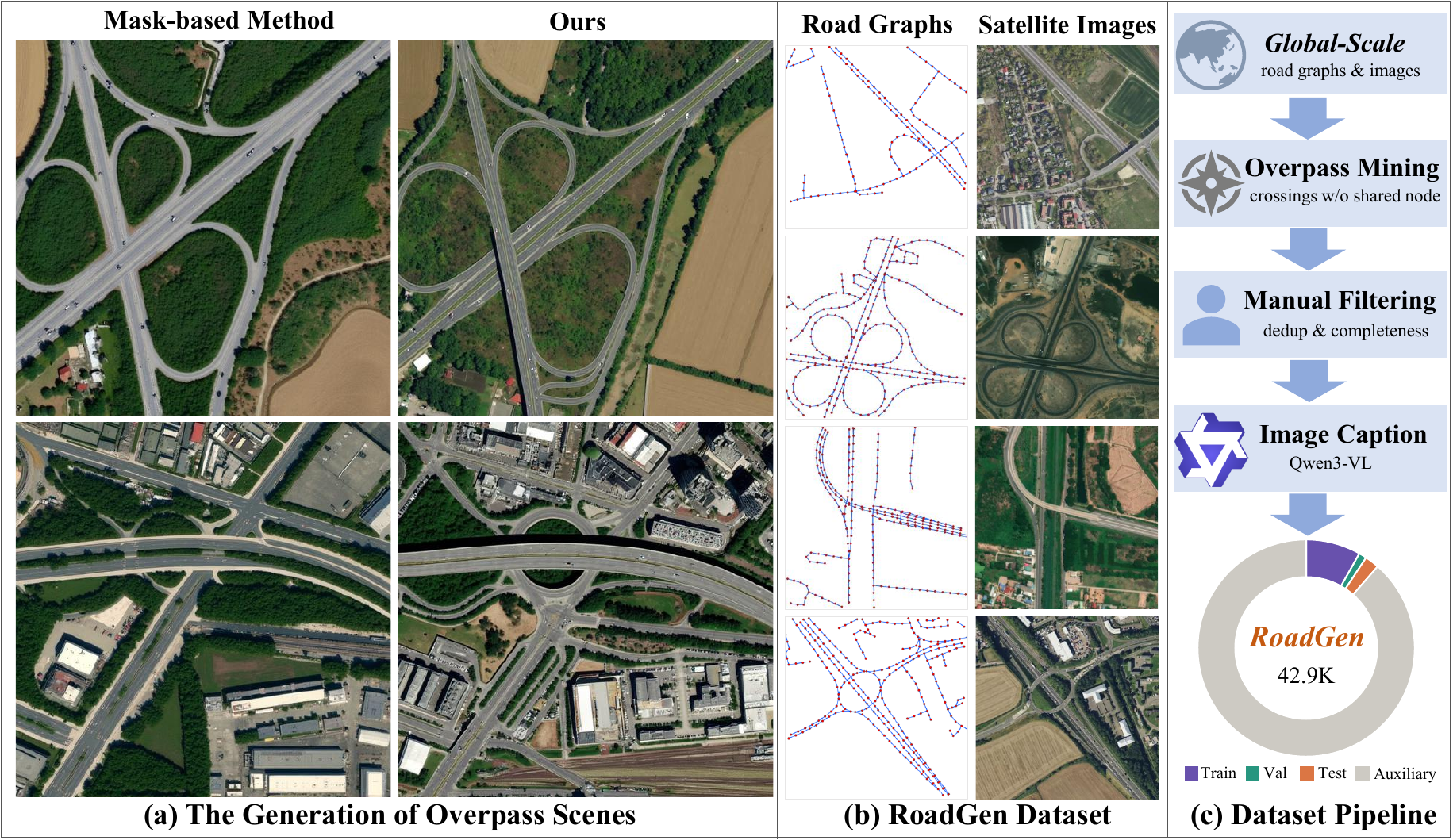}
  \captionof{figure}{(a) Under the same road layout, existing method generates overpasses as at-grade junctions, whereas Graph2Road generates grade-separated structures. (b) Paired road graphs and satellite images in RoadGen. (c) RoadGen construction pipeline from \textit{Global-Scale}.}
  \label{fig:intro_vis}
\end{center}
}]

\begingroup
\renewcommand{\thefootnote}{}
\footnotetext{%
  \noindent
  \begin{minipage}[t]{\linewidth}
    \textsuperscript{*}Equal contribution.\\
    \textsuperscript{\dag}Corresponding author
    (caoxiangyong@mail.xjtu.edu.cn).
  \end{minipage}%
}
\endgroup

\begin{abstract}

Overpasses are among the most complex structures in road networks, yet paired satellite imagery and road graphs of overpass scenes remain scarce, as multilevel occlusion makes road graph annotation costly. Generating satellite imagery from road graphs offers a scalable alternative, but existing remote sensing generators rely on two dimensional conditions such as masks and edge contours, which cannot distinguish a crossroad from an overpass sharing the same footprint. In this paper, we propose Graph2Road, a framework that generates remote sensing imagery of overpass scenes guided by road graphs, whose explicit connectivity resolves this topological ambiguity. First, we construct RoadGen, a dedicated dataset centered on overpasses that pairs satellite images with road masks, local road graphs, and captions. Second, we design the Graph Spatial Encoder (GSE), which encodes local road trajectories and crossing connectivity into edge and relation tokens that participate in the joint attention of a diffusion transformer. Third, since road graphs do not specify which road passes above, we propose Overpass Structure Optimization (OSO), a crossing weighted preference optimization method that steers the generator toward physically plausible overpass structures. Experiments show that Graph2Road generates more realistic overpass-scene imagery and preserves road-network topology more faithfully than state-of-the-art methods.
\end{abstract}    
\section{Introduction}
\label{sec:intro}

Overpasses are essential components of modern road networks: they connect arterial roads at varying heights, converge traffic flows, and exhibit the most complex topological structures encountered in transportation planning and urban spatial analysis \cite{porta2006network,wang2016review}. Formally modeled as road graphs where nodes record spatial coordinates and edges represent their connectivity \cite{bastani2018roadtracer}, these complex networks present severe data acquisition bottlenecks. Overpass scenes are precisely where paired satellite imagery and road graphs are hardest to obtain: roads at different levels occlude one another, making road graph annotation significantly more costly than for ordinary roads \cite{xu2022rngdet,gao2021novel}.

% Consequently, generating satellite images of overpass scenes based on the road graphs is of high value, as it not only facilitates the simulation of planned or hypothetical road networks but also provides annotated training data for road graph extraction.

Recently, conditional diffusion models have been increasingly adopted in remote sensing image generation \cite{liu2024diffusion}. By generating images from given spatial layouts or annotations, they offer a way to mitigate the manual labeling bottleneck in paired dataset curation~\cite{zhao2023label}. For example, AeroGen \cite{tang2025aerogen} generates detection training samples from bounding box layouts, and SatSynth \cite{toker2024satsynth} jointly generates image and mask pairs for semantic segmentation. Similarly, GeoSynth and CRS-Diff \cite{sastry2024geosynth,tang2024crs} incorporate maps, edge contours, masks, and metadata for layout controllable generation. 

\begin{figure}[t]
  \centering
%   \fbox{\rule{0pt}{2in} \rule{0.9\linewidth}{0pt}}
   \includegraphics[width=0.9\linewidth]{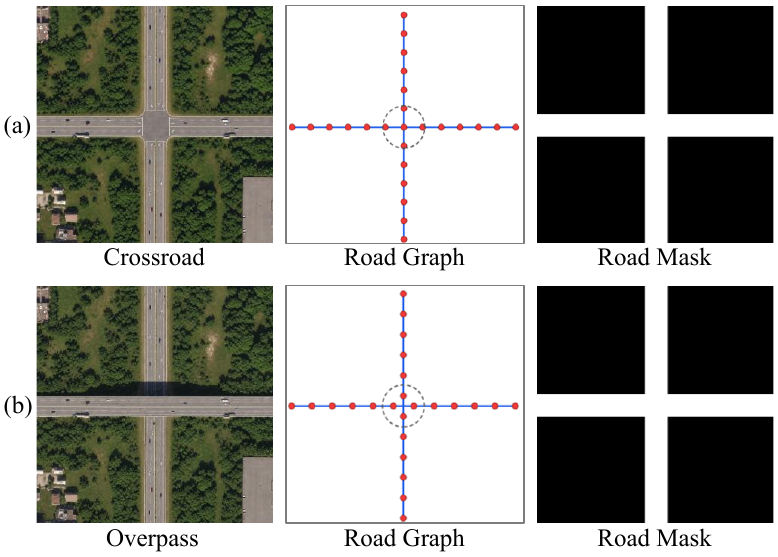}
   \caption{Comparison of road representations for a crossroad and an overpass. (a) A crossroad, where the two roads meet at grade. (b) An overpass, where one road passes over the other. Road masks fail to distinguish the two scenes, whereas road graphs differentiate them through connectivity at crossings.}
   \label{fig:maskvsgraph}
   \vspace{-3mm}
\end{figure}

However, these methods typically rely on two dimensional conditions such as masks, edge contours, and bounding boxes, which describe where roads lie on the image plane rather than how they connect, making them insufficient for overpass scenes \cite{he2022td,he2020sat2graph}. As shown in Figure \ref{fig:maskvsgraph}, the same road mask may correspond to either a crossroad or an overpass. A generator conditioned solely on the mask thus cannot distinguish the two and often generates overpasses as at-grade crossroads, as illustrated in Figure~\ref{fig:intro_vis}(a). In contrast, a road graph resolves this ambiguity through explicit connectivity: crossroads sharing a node are connected, whereas those crossing without a shared node are vertically separated. Conversely, the road mask provides the road widths and spatial extents that the road graph lacks. Injecting the road graph alongside the road mask as conditions therefore supplies complementary guidance on topology and geometry for overpass scene generation.

% However, for some complex road scenarios, it is insufficient to rely solely on masks and edge contours of the road’s geometric surface as control information \cite{li2019topological}. As shown in Figure \ref{fig:maskvsgraph}, the same road mask may correspond to either an intersection within the same level or a multi-level overpass \cite{he2022td}. Conversely, a road graph resolves this ambiguity by explicitly indicating segment connectivity through the presence of a shared node at the crossing \cite{mattyus2017deeproadmapper}. Injecting the road graph as an explicit control condition into the generative model thus enables joint modeling of geometric layouts and topological connections\cite{deng2026gdit}, enforcing more precise structural guidance for complex road scene generation.

Nevertheless, leveraging road graphs for overpass scene generation presents three
challenges. First, paired data are lacking: generation datasets provide captions,
layouts, or masks~\cite{sastry2024geosynth,tang2024crs} without crossing connectivity, while road graph
datasets such as \textit{Global-Scale}~\cite{yin2025towards} cover general road networks
without overpass subsets or captions. Second, road graphs are discrete structures whose
connectivity, unlike dense masks and edge maps, cannot be conveyed by spatial alignment
alone. Third, road graphs do not specify the vertical ordering of crossing
roads~\cite{zheng2017representation,schpok2011geometric}: a graph indicates that two roads cross without
connecting, yet omits which one passes above, so the generator may produce
configurations that contradict real-world priors.

To address these challenges, we propose Graph2Road, a road graph guided framework for remote sensing image generation in overpass scenes. First, to overcome the data bottleneck, we construct RoadGen based on
\textit{Global-Scale}~\cite{yin2025towards} through targeted overpass mining, manual filtering, and automated captioning, thereby obtaining a dedicated multimodal dataset for road generation, which pairs satellite imagery with road masks, local road graphs and textual
descriptions (shown in Figure \ref{fig:intro_vis}(b) and (c)). Second, to bridge the gap between discrete graph topology and spatial conditioning, we design the \textbf{Graph Spatial Encoder} (GSE), which extracts local road trajectories and crossing connection states around overpass regions and encodes them into edge tokens and relation tokens to guide the diffusion model alongside text and mask features. Finally, since the graph leaves the vertical ordering unspecified and the generator may thus produce implausible overpasses, we introduce \textbf{Overpass Structure Optimization} (OSO), which refines the generator using structural preference pairs sampled under identical conditions to encourage more plausible overpass structures, continuous road segments, and coherent occlusions. The main contributions of this paper are summarized as follows:
\begin{itemize}
    \item We introduce RoadGen, a dataset for generating satellite imagery of
overpass scenes. Derived from \textit{Global-Scale}~\cite{yin2025towards},
RoadGen pairs each image patch with a road mask, a road graph, and
a text caption.
    \item We propose Graph2Road, which leverages the \textbf{Graph Spatial Encoder} (GSE) to transform local road trajectories and crossing connectivity into structured edge and relation tokens, effectively overcoming the topological ambiguities of planar mask conditions.
    \item We establish \textbf{Overpass Structure Optimization} (OSO) to mitigate implausible stacking and occlusions in generated overpasses. OSO provides targeted preference supervision grounded in real imagery and focuses it on crossing regions derived from the road graph, steering the generator towards more realistic overpass structures.

\end{itemize}

\section{Related Work}

\subsection{Controllable Remote Sensing Generation}
Controllable diffusion models generate images under spatial conditions beyond text. ControlNet \cite{zhang2023adding} injects dense conditions such as edge and segmentation maps into a frozen U-Net \cite{ronneberger2015u} through a trainable encoder copy. With the shift to diffusion transformers \cite{peebles2023scalable,esser2024scaling,khanna2024diffusionsat}, OminiControl \cite{tan2025ominicontrol} and EasyControl \cite{zhang2025easycontrol} instead encode condition images as tokens that join the text and image tokens in multimodal attention, enabling lightweight control of backbones such as FLUX.1 \cite{labs2025flux,flux2024}. In remote sensing, such mechanisms have been adapted to various conditions \cite{liu2025text2earth,yang2026omni,yu2024metaearth}. For example, GeoSynth \cite{sastry2024geosynth} and CRS-Diff \cite{tang2024crs} combine text with maps, edge contours, masks, and metadata, SatSynth \cite{toker2024satsynth} jointly generates images and segmentation masks, AeroGen \cite{tang2025aerogen} conditions on horizontal and oriented bounding boxes, and EarthSynth \cite{pan2025earthsynth} trains a unified generator for multiple downstream tasks. Scene graph to image methods~\cite{johnson2018image} also condition generation on
graphs, but their nodes and edges denote objects and semantic relations rather than
geometric road topology. Recently, TerraDiT-$\Omega$~\cite{wei2026terradit} represents geospatial primitives as vector coordinate sequences and encodes each instance as an independent token to guide synthesis. However, it relies solely on independent instances without modeling the connectivity among them, which is insufficient for complex road structures such as overpasses.

% Conditional diffusion models have been widely adopted for remote sensing image generation, guiding the synthesis process through scene descriptions, spatial layouts, and task specific annotations. For instance, GeoSynth~\cite{sastry2024geosynth} integrates textual or geographic context with image based layout guidance, while CRSDiff~\cite{tang2024crs} incorporates multimodal conditions to achieve controllable synthesis. Toward downstream task oriented data generation, SatSynth~\cite{toker2024satsynth} jointly models satellite imagery and segmentation masks, whereas AeroGen~\cite{tang2025aerogen} conditions generation on both horizontal and oriented bounding boxes to synthesize training samples for object detection. Going a step further, TerraDiT~$\Omega$~\cite{sastry2026terradit} unifies native geospatial primitives including polygons, polylines, bounding boxes, and points, guiding satellite image synthesis via geometry aware local attention. Similarly, GDiT~\cite{deng2026gdit} converts semantic maps into graph structures, fusing the geometric and semantic attributes of geographic objects to steer remote sensing image generation. Nevertheless, these approaches primarily target general remote sensing scenes, where structural control focuses on object geometry and planar spatial arrangements. Modeling the intricate topological connectivity of intersecting roads within multilevel overpass scenes remains largely underexplored.  

\subsection{Road Graph Extraction}
Road modeling requires not only the spatial morphology of roads, but also the topological connectivity among road segments. Segmentation based methods typically represent road regions as pixel level masks; for instance, BT-RoadNet~\cite{zhou2020bt} incorporates boundary and topological cues to improve the completeness of road extraction. However, pixel masks alone lack explicit topological structure. For downstream tasks such as navigation and motion planning in autonomous driving \cite{immel2026sdtagnet,yin2026driver2map}, vector road graphs are essential because they preserve both segment geometry and the connectivity that determines route traversability. Consequently, RoadTracer~\cite{bastani2018roadtracer} constructs road graphs via image guided iterative search, whereas Sat2Graph~\cite{he2020sat2graph} predicts road graph structures through a unified graph tensor encoding. More recently, SAM-Road~\cite{hetang2024segment} adapts the pretrained Segment Anything Model \cite{kirillov2023segment} to construct road networks from remote sensing imagery by coupling road geometry prediction with topological connectivity inference. In overpass scenes, structural occlusions often fragment continuous roads into disjoint visible segments, substantially complicating connectivity recovery. To address these challenges, SAM-Road++~\cite{yin2025towards} and LineGraph2Road~\cite{wei2026linegraph2road} further investigate road connectivity reconstruction in intricate scenarios, offering valuable insights into topological modeling. Nevertheless, while these studies focus on extracting road graphs from remote sensing imagery, translating the geometric trajectories and topological connectivity of an existing road graph into effective conditioning signals for remote sensing image generation remains an open issue.

\subsection{Preference Optimization in Image Generation}

Preference optimization guides generative models toward desired outputs by comparing multiple candidates conditioned on the same input, particularly when desired structural qualities are difficult to formulate through predefined loss functions. In language generation, Direct Preference Optimization (DPO)~\cite{rafailov2023direct} directly updates the model using paired preference responses without training a separate reward model. Extending DPO to image generation, Diffusion-DPO~\cite{wallace2024diffusion} optimizes diffusion models by contrasting relative denoising errors between preferred and dispreferred images. Nevertheless, these methods typically compute the objective over the entire image. In remote sensing imagery, roads typically occupy only a sparse fraction of pixels, whereas background elements such as vegetation and buildings dominate the vast majority of the scene. Consequently, optimizing errors over the whole image inevitably dilutes the supervision signal and weakens the refinement of local road structures.

\section{RoadGen Dataset}
\label{sec:roadgen}
% Overview of Graph2Road. Conditioned on text, road masks, and road graphs, the model generates remote sensing imagery of complex overpass scenes. The GSE transforms local road paths and connectivity into edge and relation tokens, which participate in joint attention alongside text, mask, and noisy latent tokens. In OSO post training, multi seed candidates generated under identical conditions are evaluated against real imagery to pair realistic and implausible overpass structures, updating the LoRA and GSE parameters.

\begin{figure*}[t]
  \centering
%   \fbox{\rule{0pt}{2in} \rule{0.9\linewidth}{0pt}}
   \includegraphics[width=1\linewidth]{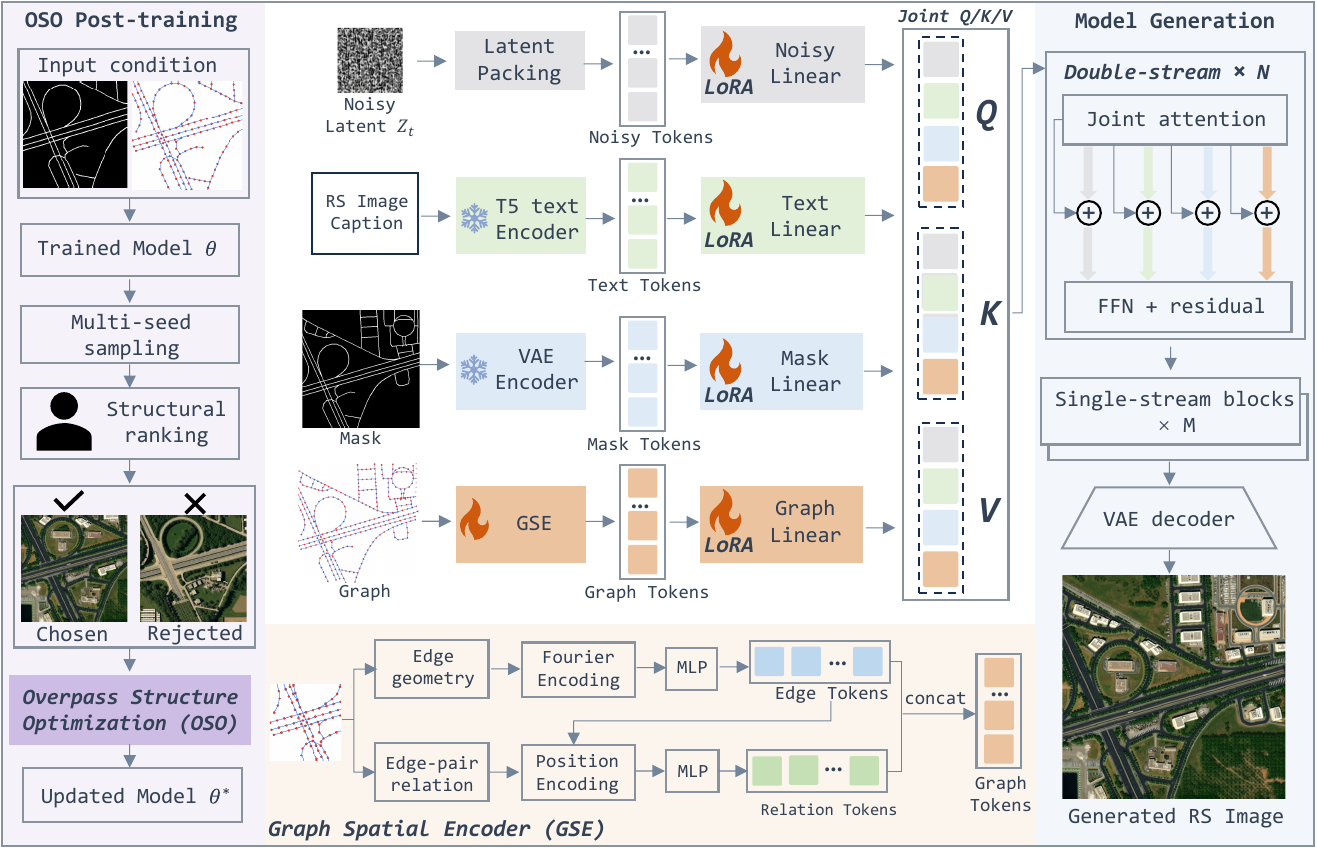}
   \caption{\textbf{Overview of Graph2Road}. Conditioned on text, road masks, and road graphs, the model generates remote sensing imagery of overpass scenes. GSE encodes graphs into edge and relation tokens for joint attention. In OSO Post-training, multi seed candidates under identical conditions are compared against real images to pair realistic and implausible structures, updating the LoRA and GSE parameters.}
   \label{fig:method}
   % \vspace{-1em}
\end{figure*}

% We curate RoadGen upon the \textit{Global-Scale}, a benchmark offering paired satellite imagery and road graph annotations across diverse geographic environments. To extract overpass scenes, we identify crossings within the road graphs where road segments intersect geometrically without a topological connection. Around each candidate, we randomly sample a crop center within a 100 pixel radius to extract a $512 \times 512$ patch paired with its road mask and local graph. After manual filtering, we prompt a Qwen vision language model to annotate each retained patch with a concise English caption of the visible scene. These curated overpass samples inherit the original training, validation, and test splits of their source images in GlobalScale.   

% To enrich the road layouts and background contexts available during training, we further slice the original GlobalScale training images into uniform $512 \times 512$ grid patches. Equipped with matching masks, local graphs, and captions generated by Qwen, these grid patches are integrated into the RoadGen training split as auxiliary data. Thus, the training set integrates targeted overpass samples with general road patches, while the validation and test sets comprise solely overpass samples, with all patches from validation and test source images excluded from training.

We build RoadGen upon \textit{Global-Scale} \cite{yin2025towards}, a benchmark that pairs satellite imagery with road graph annotations across diverse geographic environments. Figure~\ref{fig:intro_vis}(c) summarizes the construction pipeline. See the supplementary material for dataset statistics and implementation details.

\noindent\textbf{Overpass samples.} We locate candidate overpasses as crossings where road segments intersect geometrically without sharing a graph node. For each candidate, we randomly sample a crop center within a 256 pixel radius and extract a $512\times512$ patch with its road mask and local road graph, preventing overpasses from always appearing at the image center. We then manually filter out duplicate scenes or incomplete overpasses truncated near patch borders, and prompt Qwen3-VL-32B \cite{bai2025qwen3} to caption each retained patch. Overpass samples inherit the splits of their source images in \textit{Global-Scale}, yielding 3,500 training, 497 validation, and 917 test samples. In the test set, overpass and crossroad crossings occur at a ratio of approximately 1:1.8, so evaluation covers both crossing types.

\noindent\textbf{Auxiliary samples.} To enrich road layouts and backgrounds during training, we further extract 38,000 auxiliary patches from the \textit{Global-Scale} training images and generate their masks, road graphs, and captions using the same procedure. These samples are added only to the training split and no patch from their source images leaks into test.

% To enrich road layouts and backgrounds during training, we further split the \textit{Global-Scale} training images into 38,000 samples and generated the matching masks, road graphs and captions in the same way. These samples are added only to the training split and no patch from their source images leaks into test.
\section{Method}

\subsection{Overall Methodology}

Graph2Road generates remote sensing imagery of overpass scenes conditioned on textual descriptions, road masks, and road graphs. Given a condition tuple $C=(T,M,G)$, the generator produces an image $\hat{I}=F_{\theta}(T,M,G,z)$, where $T$, $M$, $G$, and $z$ denote the text caption, road mask, road graph, and sampling noise, respectively.

The training framework comprises two stages. In the first stage, the Graph Spatial Encoder (GSE) encodes road graphs into conditioning tokens that guide the diffusion backbone alongside text and mask features. In the second stage, Overpass Structure Optimization (OSO) post trains the generator using structural preferences among candidates sampled under identical conditions, encouraging plausible overpass structures and coherent occlusions at overpasses.
% Graph2Road synthesizes remote sensing imagery of overpass scenes by jointly conditioning on textual descriptions, road masks, and road graphs. Given a condition set $C=(T,M,G)$, the generator produces an image $\hat{I}=F_{\theta}(T,M,G,z)$, where $T$, $M$, $G$, and $z$ denote the text caption, road mask, road graph, and sampling noise, respectively. Specifically, text provides high level scene semantics, masks delineate road widths and spatial extents, and graphs encode road geometry and topological connectivity. As illustrated in Figure \ref{fig:method}, these complementary conditions jointly guide the image synthesis process.  

% The proposed framework comprises two stages: conditional generation and structural preference optimization. During conditional generation, the Graph Spatial Encoder (GSE) transforms discrete road graphs into conditioning tokens that guide the diffusion model alongside text and mask features. Subsequently, Overpass Structure Optimization (OSO) refines the pretrained generator using structural preferences among candidate images sampled under identical conditions, encouraging more realistic vertical relationships and coherent occlusions in the generated overpass images. 

\subsection{Graph Spatial Encoder}
\label{sec:gse}

% Rather than rasterizing the graph, we encode it directly as tokens: a node marker at a crossing spans only a few pixels and is compressed into roughly a single latent token, making connected and unconnected crossings hard to distinguish.
Although road graphs resolve crossing ambiguities that road masks cannot, their discrete nodes and edges do not fit naturally into existing conditioning mechanisms designed for dense spatial inputs. To bridge this gap, we design the Graph Spatial Encoder (GSE) to transform local road graphs around overpasses as conditioning graph tokens. Specifically, GSE extracts local road paths and connections at overpasses and represents them as edge tokens and relation tokens to control the generation process.

\noindent\textbf{Edge Encoding.} Given a road graph $G$, we first locate candidate overpass crossings where edges intersect geometrically without sharing a topological node. We cluster these candidates within a $64$ pixel distance threshold and take the cluster centroids as local neighborhood centers. Around each center, original graph edges within $64$ pixels are selected as seeds and traced bidirectionally along connected nodes. At branches, tracing continues along the edge maximizing the dot product with the current heading, with each side containing at most eight nodes.

We then merge the bidirectional paths into a single polyline and uniformly sample six ordered points along its arc length, representing the $i$th local road path $p_i$ as:
\begin{equation}
p_i = [(x_{i,1}, y_{i,1}), \ldots, (x_{i,6}, y_{i,6})] \in \mathbb{R}^{6 \times 2}.
\end{equation}
After obtaining the paths for all overpasses, we assign each path a unique index within the conditioning sequence. The sampled coordinates of each path are projected via Fourier encoding $\gamma_F$ \cite{tancik2020fourier} and an MLP, then summed with a learnable index embedding $e_i$:
\begin{equation}
t_i^{\mathrm{edge}} = \mathrm{MLP}_{\mathrm{edge}}(\gamma_F(p_i)) + e_i.
\end{equation}

\noindent\textbf{Edge Relations Encoding.} Since overpass scenes typically involve multiple road paths, we extract their local connectivity directly from the input road graph. For each local region $R$, we construct a relation set:
\[
\mathcal{R}
=
\left\{
\left(p_i,p_j,c_{ij}\right)
\;\middle|\;
(i,j)\in\mathcal{P}_R,\ i<j
\right\},
\]
where \(\mathcal{P}_R\) denotes the set of road path pairs within $R$, and \(c_{ij}\in\{0,1\}\) specifies their connectivity at $R$. Specifically, \(c_{ij}=1\) indicates a direct connection through a shared graph node, whereas \(c_{ij}=0\) indicates that there is no direct connection in the given local region. Connectivity labels are determined from the original road graph and remain unchanged during resampling.

Each extracted relation is encoded by concatenating the edge tokens of the participating road paths with their connectivity label. For \((i,j)\in\mathcal{P}_R\) with \(i<j\), we obtain
\[
t_{ij}^{\mathrm{rel}}
=
\mathrm{MLP}_{\mathrm{rel}}
\bigl([t_i^{\mathrm{edge}},t_j^{\mathrm{edge}},c_{ij}]\bigr).
\]
Here, brackets denote feature concatenation, which serves as the positional relation encoding in Figure~\ref{fig:method}. The edge tokens provide the geometric representations of the two paths, while \(c_{ij}\) specifies their connectivity at the crossing. The fixed order \(i<j\) provides a consistent representation of each pair. Each relation token thus associates local connectivity with the corresponding road geometry, providing structural control conditions for the overpass region.

\noindent\textbf{Graph Conditional Embedding.} Concatenating the edge tokens and relation tokens along the sequence dimension yields the complete graph conditioning tokens:
\begin{equation}
T_G = \mathrm{Concat}(T_{\mathrm{edge}}, T_{\mathrm{rel}}).
\end{equation}
As illustrated in Figure \ref{fig:method}, $T_G$ is projected through a linear layer with LoRA \cite{hu2021lora} and fed into the joint attention blocks of the diffusion transformer alongside the text, mask, and noisy latent tokens. While the road mask constrains global road occupancy and widths, GSE injects local trajectories and crossing connectivity around overpasses, jointly guiding structurally faithful image generation.

\subsection{Overpass Structure Optimization}
\label{sec:oso}
While GSE enables the generator to distinguish overpasses from crossroads through road graphs, it does not specify the vertical ordering of intersecting paths in overpasses. Under identical conditions, the generator may therefore produce varying vertical scenarios, some of which contradict real world priors, e.g., a riverside road running over a river crossing bridge. To address this, we propose Overpass Structure Optimization (OSO), which post trains the generator using structural preferences grounded in real imagery and concentrates this supervision on overpass regions.

\noindent\textbf{Structural Preference Data Construction.}
After first-stage training, we fix the conditions $C=(T,M,G)$ and sample
eight candidates with distinct random seeds:
\begin{equation}
  I_k = F_{\theta_0}(C, z_k), \quad k = 1,\dots,8,
\end{equation}
where $\theta_0$ denotes the first-stage parameters. For each group, we manually inspect the overpass structures of the candidates and
select the one most consistent with the ground-truth image as the chosen image $I^w$,
and the most physically implausible one as the rejected image $I^l$:
\begin{equation}
  \mathcal{D}_{\text{pref}} = \{(C, I^w, I^l)\}.
\end{equation}
All pairs are constructed from the RoadGen training split. The preference pairs provide supervision for vertical ordering, which is not explicitly encoded in the road graph.

\begin{table*}[t]
    \centering
    \caption{Quantitative comparison on RoadGen. KID is reported as mean
$\pm$ standard deviation. We compute APLS by comparing shortest-path
lengths in the input road graph with those in the graph extracted from
each image by SAM-Road++~\cite{yin2025towards}. Best results are in bold.}
    \label{tab:quantitative_comparison}
    \small
    \setlength{\tabcolsep}{5pt}
    \begin{tabular}{@{}lcccccc@{}}
        \toprule
        %         \toprule
        Method
        & FID $\downarrow$
        & KID $\downarrow$
        & LPIPS $\downarrow$
        & SSIM $\uparrow$
        & PSNR $\uparrow$
        & APLS $\uparrow$ \\
        \midrule

        CRS-Diff \cite{tang2024crs}
        & 85.29
        & $0.04228 \pm 0.00510$
        & 0.5727 & 0.0865 & 10.6033 & 27.85 \\

         GeoSynth \cite{sastry2024geosynth}
        & 157.60
        & $0.12849 \pm 0.01036$
        & 0.5802 & 0.0847 & 10.3489 & 30.65 \\

        TerraDiT-$\Omega$~\cite{wei2026terradit}
        & 83.34
        & $0.04027 \pm 0.00491$
        & 0.6249 & 0.0941 & 10.7407 & 33.38\\

        ControlNet-FLUX \cite{zhang2023adding}
        & 72.96
        & $0.03882 \pm 0.00478$
        & 0.5627 & 0.0949 & 10.7026 & 36.56\\

        EarthSynth \cite{pan2025earthsynth}
        & 123.65
        & $0.07866 \pm 0.00678$
        & 0.5686 & 0.0913 & 10.2461 & 37.93 \\

        \textbf{Ours}
        & \textbf{70.89}
        & $\mathbf{0.02874 \pm 0.00463}$
        & \textbf{0.5235}
        & \textbf{0.1012}
        & \textbf{11.0690}
        & \textbf{52.11}\\
      
        % 原有表头和数据行放在这里
        \bottomrule
    \end{tabular}
\end{table*}

\noindent\textbf{Crossing-Weighted Denoising Error.}
Vertical ordering is revealed by pixels around
overpasses, which occupy only a small proportion of the image. Averaging the
denoising error over the full image lets background regions such as
vegetation and buildings dominate the preference signal. We therefore use the crossing centers $\{c_k\}$ identified from the road graph (Sec.~\ref{sec:gse}) to construct a spatial weight map:
\begin{equation}
\label{Eq:w}
  W(u) = \lambda_b + (1-\lambda_b)\max_k
  \exp\!\left(-\frac{\lVert u - c_k \rVert_2^2}{2\rho^2}\right),
\end{equation}
where $u$ indexes latent positions, $c_k$ is projected to the latent
resolution, $\rho$ is set so that the high-weight region covers the
crossing and its adjoining road segments, and $\lambda_b \in (0,1)$ retains
a base weight elsewhere. Following the rectified flow formulation \cite{liu2022flow,lipman2022flow} of the
backbone, the noisy latent of image $I^a$ is
$z_t^a = (1-t)\,z^a + t\,\epsilon$, and we define the weighted
denoising error as:
\begin{equation}
\label{eq:7}
  d_\theta^a =
  \frac{\sum_u W(u)\,
  \lVert v_\theta(z_t^a, t, C)_u - (\epsilon - z^a)_u \rVert_2^2}
  {\sum_u W(u)},
\end{equation}
for $a \in \{w, l\}$, with $d_{\text{ref}}^a$ computed analogously by the frozen reference model.
Within each preference pair, both images and both models share the same
$W$, $t$, and $\epsilon$.

\noindent\textbf{Preference Optimization.}
We initialize the trainable model with the first-stage weights and keep a
frozen copy as the reference. The relative denoising score
$s_\theta^a = d_{\text{ref}}^a - d_\theta^a$ measures how much the
trainable model reduces the error relative to the reference. OSO enlarges
the score margin between the chosen and rejected images:
\begin{equation}
  \mathcal{L}_{\text{OSO}} = -\mathbb{E}_{\mathcal{D}_{\text{pref}},t,\epsilon}
  \left[\log\sigma\big(\beta\,\omega(t)\,(s_\theta^w - s_\theta^l)\big)\right],
\end{equation}
where the expectation is over $(C, I^w, I^l) \sim \mathcal{D}_{\text{pref}}$,
$t$, and $\epsilon$, $\sigma(\cdot)$ is the sigmoid function, $\beta$ controls the
deviation from the reference model, and $\omega(t)$ is the
timestep weighting. %Only the LoRA and GSE parameters are updated.

% Note that the weighted error remains a flow matching error rather than an
% explicit measure of vertical correctness: the ordering information comes
% solely from the preference pairs, while $W$ determines where this
% supervision is applied. The two designs are thus complementary: preference
% pairs specify \emph{which} structure is preferred, and the weight map
% specifies \emph{where} the model is optimized.
\vspace{-1.5mm}

\section{Experiments}
\label{sec:exp}

\subsection{Implementation Details}

\textbf{Training Details.} We build Graph2Road on FLUX.1-dev \cite{labs2025flux,flux2024} and train it in two stages.
Throughout training, the backbone remains frozen, and only the rank-16 LoRA adapters and the Graph Spatial Encoder (GSE) are updated.
In the first stage, we perform supervised fine-tuning conditioned
jointly on text, road masks, and road graphs for five epochs.
In the second stage, we initialize the model from the first-stage
checkpoint and apply Overpass Structure Optimization (OSO) for
1,000 steps using 1,000 manually constructed preference pairs.
Both stages use AdamW, with learning rates of $2 \times 10^{-4}$
and $2 \times 10^{-5}$ for the first and second stages, respectively.
We use BF16 mixed precision and an image resolution of
$512 \times 512$ pixels at $1\,\mathrm{m/pixel}$.

% The details of data preparation and
% dataset splits are provided in the Supplementary Material.

\textbf{Baselines.} We compare with ControlNet-FLUX~\cite{zhang2023adding}, CRS-Diff~\cite{tang2024crs}, GeoSynth~\cite{sastry2024geosynth}, 
EarthSynth~\cite{pan2025earthsynth}, and
TerraDiT-$\Omega$~\cite{wei2026terradit}. The first four are
conditioned on the same text captions and road masks as Graph2Road. For
TerraDiT-$\Omega$ \cite{wei2026terradit}, we convert the input road graph into polylines. All baselines are fine-tuned on the full RoadGen training split.

% \textbf{Training Details.} Our method uses FLUX.1-dev as the backbone and follows a two-stage training strategy. In the first stage, we perform supervised fine-tuning conditioned jointly on text, road masks, and road graphs. The backbone parameters are frozen, while the LoRA adapters with a rank of 16 and the graph encoder are trained for five epochs at a learning rate of \(2\times10^{-4}\). In the second stage, we initialize the model with the first-stage weights and perform direct preference optimization (DPO) using manually constructed preference pairs. We use the AdamW optimizer with a learning rate of \(2\times10^{-5}\) and select the checkpoint at step 1,200 as the final model. Both stages use BF16 mixed-precision training with an image resolution of 512 × 512 pixels and a random seed of 42. Complete training configurations and details of data preparation and partitioning are provided in the Supplementary Material.

% The APLS metric, on the other hand, focuses on the accuracy of the shortest path between two locations in the road graph. This metric is very sensitive to path quality and is well suited to assessing the accuracy of road connectivity.

\textbf{Evaluation Metrics.} We evaluate image generation quality using Fréchet Inception Distance (FID) \cite{heusel2017gans}, Kernel Inception Distance (KID) \cite{binkowski2018demystifying}, Learned Perceptual Image Patch Similarity (LPIPS) \cite{zhang2018unreasonable}, Structural Similarity (SSIM) \cite{wang2004image}, and Peak Signal-to-Noise Ratio (PSNR) \cite{huynh2008scope}. KID is reported as the mean ± standard deviation. To assess road-network topology, we use SAM-Road++ \cite{yin2025towards} to extract road graphs from the generated images and compute Average Path Length Similarity (APLS) \cite{van2018spacenet} between the extracted graphs and the corresponding input graphs. %Lower FID, KID, and LPIPS values and higher SSIM, PSNR, and APLS values indicate better performance.
\begin{figure}[h]
  \centering
%   \fbox{\rule{0pt}{2in} \rule{0.9\linewidth}{0pt}}
   \includegraphics[width=0.9\linewidth]{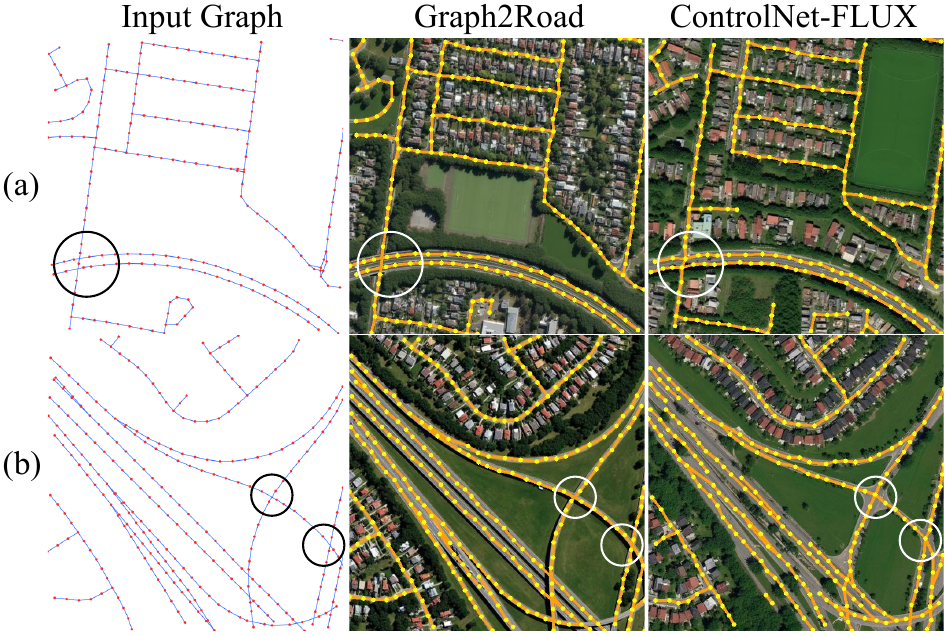}
   \caption{Comparing input graphs (left) with SAM-Road++~\cite{yin2025towards} extractions from generated images. At circled overpasses, generating a grade-separated crossing as an at-grade junction creates extra connections absent from the input graph, which lowers APLS.}
   \vspace{-2em}
   \label{fig:apls}
\end{figure}

% Comparing input graphs (left) with SAM-Road++~\cite{yin2025towards} extractions from generated images. Circled crossings show that generating a grade separated junction as level creates extra connections, which would lead to a decline in the APLS.

% \vspace{-2mm}
\subsection{Image Quality Results}

\begin{figure*}[t]
  \centering
%   \fbox{\rule{0pt}{2in} \rule{0.9\linewidth}{0pt}}
   \includegraphics[width=0.85\linewidth]{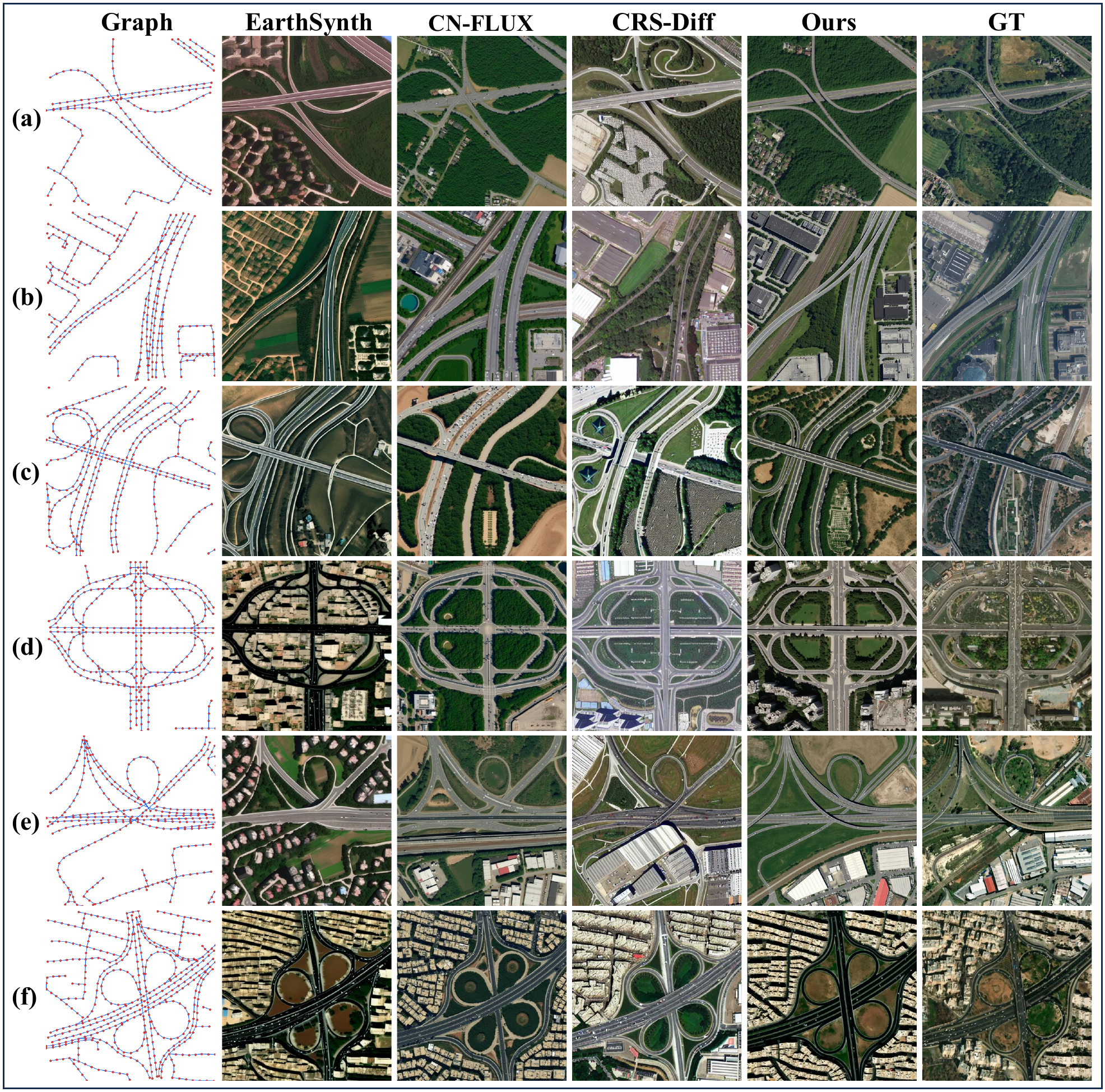}
   \caption{Qualitative comparison of Graph2Road and three baseline methods. Examples (a)–(f) illustrate different overpass conditions, highlighting how each method generates roads at overpasses with different structures. CN-FLUX abbreviates ControlNet-FLUX.}
   \label{fig:vis_compare}
\end{figure*}

Graph2Road achieves the best results on all six metrics on RoadGen (Table~\ref{tab:quantitative_comparison}). Its KID of 0.02874 is 26\% lower than that of ControlNet-FLUX (0.03882). Gains in SSIM and PSNR are more modest, likely because both metrics compare full image patches, while the road graph and mask leave surrounding buildings and vegetation largely unconstrained. To assess topological fidelity, we extract a road graph from each generated image with SAM-Road++~\cite{yin2025towards} and compute APLS between the extracted and input graphs. As shown in Figure~\ref{fig:apls}, when a model wrongly generates an input overpass as an at-grade junction (\eg, ControlNet-FLUX), the extracted graph connects the two crossing roads, creating a false shortcut absent from the input graph and thus lowering APLS. In contrast, Graph2Road preserves the overpasses, keeping the extracted roads separate. Graph2Road scores 52.11, surpassing the strongest APLS baseline, EarthSynth (37.93), by 14.18 points. For reference, the same extraction on real test images yields 59.07. Notably, TerraDiT-$\Omega$~\cite{wei2026terradit}, which encodes roads as independent polylines without connectivity, reaches only 33.38.

Figure \ref{fig:vis_compare} compares six RoadGen test scenes. ControlNet-FLUX merges the crossing roads in row (a), and both CRS-Diff and ControlNet-FLUX hallucinate spurious roads absent from the input graph in rows (a) and (b). In row (d), EarthSynth fills the interchange interior with dense buildings and renders road surfaces nearly black. Across all six scenes, Graph2Road adheres faithfully to the input road layout. Even in rows (e) and (f), individual ramps remain clearly distinguishable from through roads, with the primary visual differences from the reference imagery occurring in surrounding buildings and vegetation.

\begin{table}[h]
\centering
\caption{Downstream road graph extraction on CityScale. $*$/$\dagger$: augmented with 5k images synthesized by Graph2Road trained on RoadGen / further fine-tuned on CityScale. Subscripts denote gains over the original method.}%
 \label{tab:downstream_road_extraction}
\setlength{\tabcolsep}{4pt}
\small
\begin{tabular}{lccc}
\toprule
Method & APLS $\uparrow$\np & TOPO F1 $\uparrow$\np & IoU $\uparrow$\np \\
\midrule
SAM-Road~\cite{hetang2024segment} & 68.37\np & 77.23\np & 54.87\np \\
SAM-Road$^*$       & 68.87\up{0.50} & 77.63\up{0.40} & 55.42\up{0.55} \\
SAM-Road$^\dagger$ & \textbf{69.20}\up{0.83} & \textbf{77.94}\up{0.71} & \textbf{56.54}\up{1.67} \\
\midrule
DeH4R~\cite{gong2026deh4r} & 70.97\np & 79.71\np & 54.94\np \\
DeH4R$^*$       & 71.39\up{0.42} & 80.42\up{0.71} & 55.68\up{0.74} \\
DeH4R$^\dagger$ & \textbf{71.84}\up{0.87} & \textbf{80.99}\up{1.28} & \textbf{56.46}\up{1.52} \\
\midrule
LineGraph2Road~\cite{wei2026linegraph2road} & 70.40\np & 83.77\np & 56.82\np \\
LineGraph2Road$^*$       & 70.93\up{0.53} & 84.20\up{0.43} & 57.76\up{0.94} \\
LineGraph2Road$^\dagger$ & \textbf{71.26}\up{0.86} & \textbf{84.82}\up{1.05} & \textbf{58.17}\up{1.35} \\
\bottomrule
\end{tabular}
\end{table}

\subsection{Downstream Road Graph Extraction}
\label{sec:downstream}

We also evaluate the potential of Graph2Road as a data augmentation engine for road graph extraction, where each image is paired with its road graph, so requires no extra graph annotation. We adopt CityScale~\cite{he2020sat2graph}, a widely used dataset for this task, and three typical extractors: SAM-Road~\cite{hetang2024segment}, DeH4R~\cite{gong2026deh4r}, and LineGraph2Road~\cite{wei2026linegraph2road}. We randomly crop 5,000 patches of $512\times512$ from the $2048\times2048$ CityScale training tiles, using their road masks and graphs as conditions and captioning them as in RoadGen (Sec.~\ref{sec:roadgen}). Two generator variants, trained solely on RoadGen or further fine-tuned on CityScale, each synthesizes 5,000 images, which are mixed with the real training data under each extractor's official settings, including random cropping and rotation. %Following~\cite{gong2026deh4r}, we report APLS, TOPO F1, and IoU.

Following~\cite{gong2026deh4r}, we report APLS, TOPO F1, and IoU in Table~\ref{tab:downstream_road_extraction}. Our generated images consistently improve all three extractors on every metric. Even with the generator trained solely on RoadGen, APLS rises by 0.50, 0.42, and 0.53 for SAM-Road, DeH4R, and LineGraph2Road, respectively. Fine-tuning the generator on CityScale further enlarges these gains to 0.83, 0.87, and 0.86, accompanied by IoU improvements ranging from 1.35 to 1.67, demonstrating that narrowing the domain gap yields higher utility training data. Since the generated images reuse road graphs from the training split, these improvements stem from novel scene content, such as diverse backgrounds, buildings, and occlusions rendered under identical topology, which geometric augmentation alone cannot provide.
% As shown in Table \ref{tab:downstream_road_extraction}, augmenting training data with our synthesized images consistently improves all three extractors across every metric. Even with the generator trained solely on RoadGen, APLS rises by 0.50, 0.42, and 0.53 for SAMRoad, DeH4R, and LineGraph2Road, respectively. Fine tuning the generator on CityScale further enlarges these gains to 0.83, 0.87, and 0.86, accompanied by IoU improvements ranging from 1.35 to 1.67, demonstrating that narrowing the domain gap yields higher utility training data. Since the synthetic images reuse road graphs from the training split, these improvements stem from novel scene content, such as diverse backgrounds, buildings, and occlusions rendered under identical topology, which geometric augmentation alone cannot provide.

% As shown in Table~\ref{tab:downstream_road_extraction}, our generated images consistently improve all three extractors across every metric. The RoadGen-trained generator raises APLS by 0.50, 0.42, and 0.53 for SAM-Road, DeH4R, and LineGraph2Road, respectively, and fine-tuning on CityScale further enlarges these gains to 0.83, 0.87, and 0.86, with IoU gains of 1.35 to 1.67. Since the synthetic images reuse road graphs from the training split, these gains come from new scene content, such as varied backgrounds, buildings, and occlusions, which geometric augmentation alone cannot provide.

\subsection{Ablation Study}

\noindent\textbf{Quantitative analysis.}
Table \ref{tab:ablation_oso} reports the contribution of each component, where the first row relies solely on text and road masks. GSE yields the largest topological gain, raising APLS from 41.28 to 49.55, since without edge and relation tokens the generator cannot distinguish an at-grade crossroad from an overpass sharing the same mask footprint. OSO mainly improves perceptual fidelity, reducing LPIPS from 0.5366 to 0.5235, as its manually curated preference pairs, selected against real imagery, pull the generated scenes perceptually closer to the ground truth. SSIM remains nearly unchanged across all variants, since it requires pixel-level alignment that freely generated backgrounds cannot satisfy. Replacing the crossing-weighted denoising error (Eq. \ref{eq:7}) with uniform weighting (W=1) still lowers LPIPS to 0.5272 but raises APLS only marginally to 49.93, because overpasses occupy a small fraction of the image and the uniform objective is dominated by background regions. Concentrating supervision on crossings instead raises APLS to 52.11, indicating that OSO produces more coherent overpass structures that SAM-Road++ can parse into the correct topology.

% Table \ref{tab:ablation_oso} reports the contribution of each component, where the first row relies solely on text and road masks. GSE yields the largest gain, raising APLS from 41.28 to 49.55 and reducing LPIPS from 0.5372 to 0.5235, since without edge and relation tokens the generator cannot distinguish an at grade crossroad from an overpass sharing the same mask footprint. OSO further improves APLS from 49.55 to 52.11. We attribute this to more coherent overpass structures, e.g., continuous upper decks and consistent occlusions, which an extractor trained on real imagery can parse into the correct topology, whereas implausible stacking leads to broken or merged roads. OSO also boosts the mask conditioned variant from 41.28 to 44.12, and combining both components achieves the best overall performance.

% Table~\ref{tab:ablation_oso} reports the contribution of each component.
% Removing GSE causes the largest degradation, reducing APLS from 0.52 to
% 0.44 and increasing LPIPS from 0.5235 to 0.5366. Without the edge and
% relation tokens, the generator cannot distinguish an at-grade junction
% from a grade-separated crossing that share the same mask footprint, which
% introduces false connections or broken routes in the extracted graph.
% Removing OSO lowers APLS from 0.52 to 0.50 while leaving image-level
% metrics nearly unchanged, since implausible vertical ordering affects only
% a few pixels around crossings but can disconnect multiple routes. The two
% components are complementary: applying both improves APLS from 0.41 to
% 0.52 over the variant without either.

\begin{figure}[t]
  \centering
%   \fbox{\rule{0pt}{2in} \rule{0.9\linewidth}{0pt}}
   \includegraphics[width=0.9\linewidth]{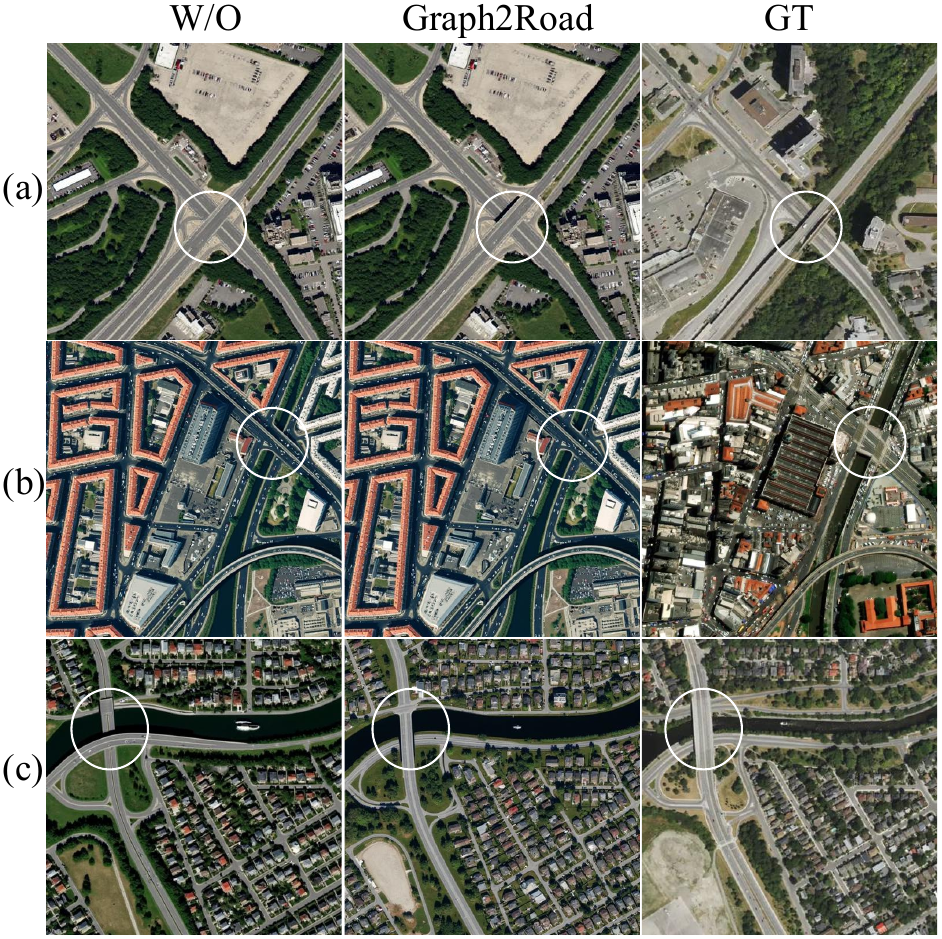}
   \caption{\textbf{Qualitative ablation of Graph2Road.} The ablated outputs
are generated without the Graph Spatial Encoder in (a) and (b),
and without Overpass Structure Optimization in (c). White circles
highlight differences in crossing structure.}
   \label{fig:w/o}
   % \vspace{-1em}
\end{figure}

\noindent\textbf{Qualitative analysis.} Figure \ref{fig:w/o} illustrates these visual effects. Without GSE, the model erroneously renders the overpass in row (a) as a planar crossroad, while also generating the crossroad in row (b) as an overpass. Incorporating GSE enables both crossings to be generated with accurate structures consistent with the ground truth, confirming that GSE effectively injects the topological connectivity encoded in the road graph. Row (c) depicts a river crossing bridge that should pass above the riverside roads. Without OSO, the generator produces a physically implausible configuration in which the riverside roads run over the bridge. With OSO, the bridge passes above both riverside roads as in the ground truth, showing that OSO steers the generator toward physically plausible overpass structures.

% \noindent\textbf{Qualitative analysis.} 
% Figure~\ref{fig:w/o} visualizes these effects. Without GSE, the
% crossings in (a) and (b) are rendered as planar junctions where the roads
% merge, whereas Graph2Road separates them into an overpass consistent with
% the ground truth. Case (c) shows a river-crossing bridge, where the bridge
% should naturally pass above the riverside roads, as confirmed by the
% ground truth. Without OSO, the model renders a counterintuitive
% configuration in which the riverside roads run over the bridge. After OSO,
% the bridge correctly passes above both roads, demonstrating that the
% structural preference supervision steers the generator toward realistic
% vertical relations.

% \begin{table}[t]
%     \centering
%     \caption{Ablation study of OSO. KID is reported as mean $\pm$ standard deviation.}
%     \label{tab:ablation_oso}
%     \resizebox{\columnwidth}{!}{%
%         \begin{tabular}{lcccc}
%             \hline
%             Variant & KID $\downarrow$ & LPIPS $\downarrow$ & SSIM $\uparrow$ & APLS $\uparrow$ \\
%             \hline
%             w/o GSE & $0.02919 \pm 0.00464$ & 0.5366 & 0.1005 & 0.44 \\
            
%             w/o OSO & $0.02966 \pm 0.00472$ & 0.5235 & 0.1011 & 0.50 \\
%             \hline
%             Full model & $0.02874 \pm 0.00463$ & 0.5235 & 0.1012 & 0.52 \\
%             \hline
%         \end{tabular}%
%     }
% \end{table}

% A check mark (\ding{51}) indicates that the component is used, and a cross (\ding{55}) indicates that it is omitted. Lower LPIPS and higher SSIM and APLS indicate better performance.

\begin{table}[t]
\vspace{-1.5mm}
    \centering
    \caption{Ablation study of the Graph Spatial Encoder (GSE) and Overpass Structure Optimization (OSO) in Graph2Road. W=1 denotes OSO with uniform weighting ($\lambda_b= 1$ in Eq. \ref{Eq:w}). }
    \label{tab:ablation_oso}
    \begin{tabular}{cc|ccc}
        \hline
        GSE & OSO & LPIPS $\downarrow$ & SSIM $\uparrow$ & APLS $\uparrow$ \\
        \hline
        \ding{55} & \ding{55} & 0.5423 & 0.1004 & 41.28 \\
        \ding{55} & \ding{51} & 0.5390 & 0.1005 & 44.12 \\
        \ding{51} & \ding{55} & 0.5366 & 0.1007 & 49.55 \\
        \ding{51} & \ding{51} (W=1) & 0.5272 & 0.1007 & 49.93 \\
        \ding{51} & \ding{51} & 0.5235 & 0.1012 & 52.11 \\
        \hline
    \end{tabular}
    \vspace{-1.5mm}
\end{table}

\vspace{-1mm}
\subsection{Limitations}
Constrained by \textit{Global-Scale}~\cite{yin2025towards} annotations,
RoadGen provides only planar road graphs, so the vertical ordering of crossings cannot be explicitly controlled; OSO
only encourages plausible stacking and relies on manually ranked preference
pairs. In future work,
we plan to extend relation tokens with layer-aware ordering derived from
OpenStreetMap \cite{haklay2008openstreetmap} and to automate preference ranking.
\vspace{-1mm}

\section{Conclusion}
We presented Graph2Road, a road-graph-guided framework for remote sensing
image generation in overpass scenes. Since road masks cannot distinguish a crossroad
from an overpass, Graph2Road conditions generation on road graphs, whose connectivity resolves this ambiguity. Built on RoadGen, it injects crossing
connectivity via GSE and learns plausible overpass structures via OSO,
achieving the best fidelity and topological consistency on RoadGen and
improving downstream road graph extraction.

% \section*{LLM Usage Statement}
% We used Qwen3-VL-32B to generate captions for the satellite image patches
% in RoadGen, as described in Section~\ref{sec:roadgen}. 

% \section*{LLM Usage Statement}
% We used Qwen3-VL-32B~\cite{bai2025qwen3} to caption satellite image
% patches in RoadGen and in the CityScale augmentation experiment (Sections~\ref{sec:roadgen} and~\ref{sec:downstream}). These captions serve as text conditions alongside
% the road masks and road graphs. The authors take responsibility for the final text, scientific claims, and reported results.

{
    \small
    \bibliographystyle{unsrt}
    \bibliography{main}
}


\clearpage
\setcounter{page}{1}
\maketitlesupplementary
\appendix

\begin{figure}[!ht]
  \centering
  \includegraphics[width=0.85\linewidth,height=0.85\textheight,keepaspectratio]{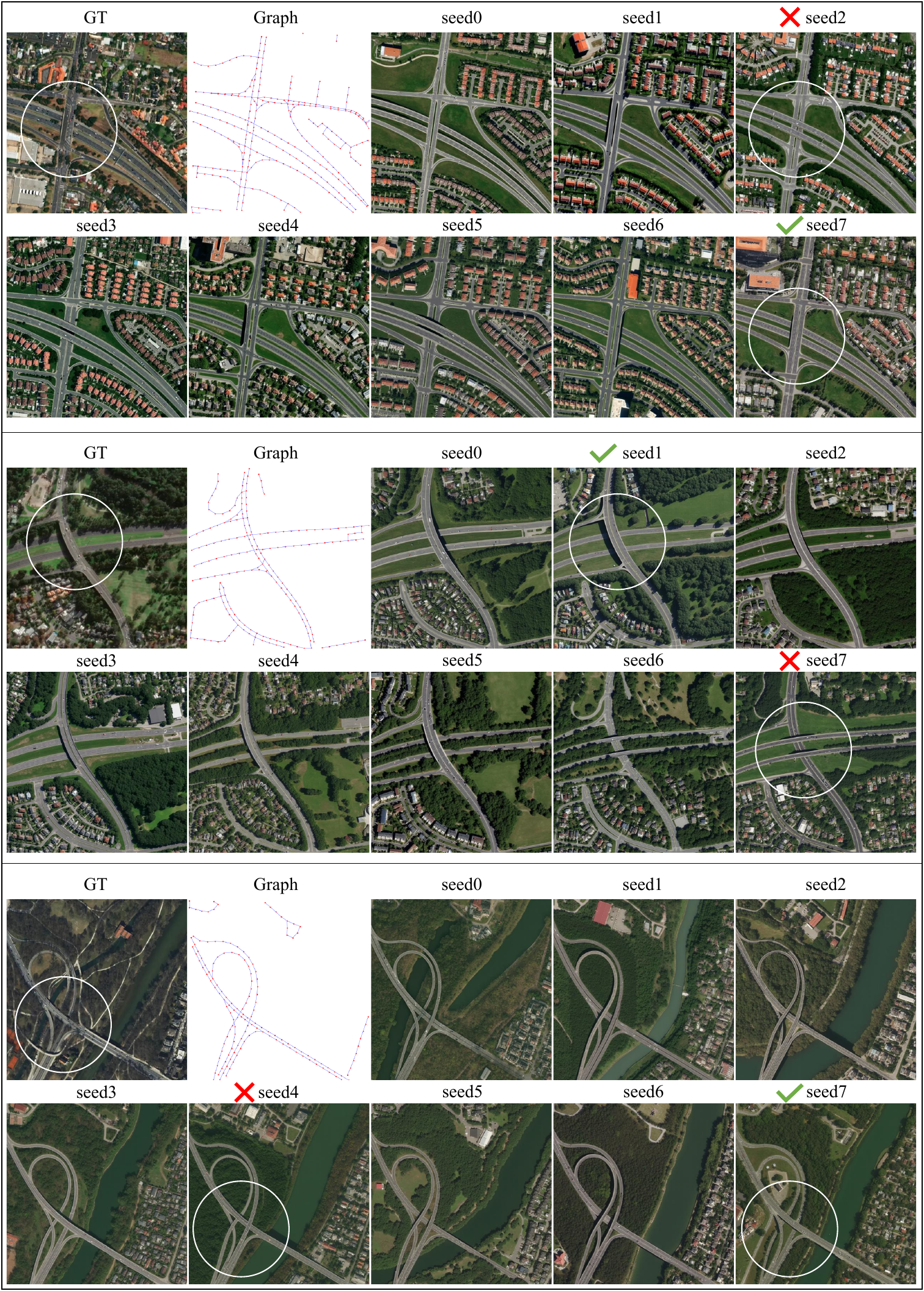}
 \caption{Candidate images for OSO preference-pair construction.
For each of three overpass scenes, we show the reference satellite
image (GT), the conditioning road graph (Graph), and eight candidate
images generated with different random seeds (seed0--seed7) using the
model checkpoint before OSO. Green check marks and red crosses indicate the chosen and rejected candidates, respectively. White circles highlight the crossing regions used for structural comparison. The chosen and rejected candidates in each set
are selected to form a preference pair for subsequent OSO training.}
  \label{fig:sup}
\end{figure}

% Keep compact spacing local to the supplementary text and tables.
\begingroup
\setlength{\parskip}{0pt}
\setlength{\tabcolsep}{5pt}
\renewcommand{\arraystretch}{0.95}
\captionsetup[table]{skip=3pt}

This supplementary material provides additional details on the RoadGen dataset (\cref{sec:data}), the Graph Spatial Encoder (\cref{sec:gse}), Overpass Structure Optimization (\cref{sec:oso}), and the evaluation protocol (\cref{sec:eval}).

\section{RoadGen Dataset Details}\label{sec:data}
\subsection{Dataset Construction}
\noindent\textbf{Overpass samples.}
RoadGen is built upon \textit{Global-Scale}. Candidate overpasses are geometric intersections of road edges without a shared node. For each candidate, we randomly sample a crop center within a 256-pixel-radius disk around the intersection and extract a $512\times512$ satellite patch with its road mask and local graph. Centers producing out-of-bounds crops are resampled. We manually remove redundant, overlapping crops and incomplete overpasses truncated at patch borders. Retained patches inherit their source images' training, validation, or test split.

\noindent\textbf{Auxiliary samples and captions.}
We grid-crop 38,000 auxiliary patches from the \textit{Global-Scale} training images to enrich road layouts and backgrounds; these are used only for training. Every sample includes a satellite image, road mask, graph, and a caption generated by Qwen3-VL-32B.

\subsection{Dataset Statistics}
RoadGen contains 42,914 patches, including 41,500 training patches (\cref{tab:roadgen_splits}).

\par\smallskip
\noindent\begin{minipage}{\linewidth}
\centering
\captionof{table}{RoadGen splits. Auxiliary patches are used for training only.}
\label{tab:roadgen_splits}
\begin{tabular}{lr}
\toprule
Subset & \#Patches \\
\midrule
Overpass training & 3,500 \\
Overpass validation & 497 \\
Overpass test & 917 \\
Auxiliary training & 38,000 \\
\midrule
Total & 42,914 \\
\bottomrule
\end{tabular}
\end{minipage}
\par\smallskip

\noindent\textbf{Crossing types.}
We cluster geometric edge intersections without shared nodes using connected-component clustering with a 64-pixel neighborhood radius to obtain overpass candidates. The same rule applied to graph nodes of degree at least four yields junction candidates. The 917 test patches contain 1,806 overpass-candidate and 3,293 junction-candidate clusters (approximately $1{:}1.82$). Counts are accumulated per patch without cross-patch deduplication. These are graph-based candidates; junction candidates are not individually verified as at-grade crossroads.

\section{Graph Spatial Encoder Settings}\label{sec:gse}
\cref{tab:gse_settings} summarizes local path extraction in GSE. We cluster candidate overpass crossings, select seed edges around each cluster centroid, and trace each seed bidirectionally. Paths are uniformly resampled along arc length before encoding.

\par\smallskip
\noindent\begin{minipage}{\linewidth}
\centering
\captionof{table}{GSE path extraction. Distances are in image pixels.}
\label{tab:gse_settings}
\begin{tabular}{lr}
\toprule
Hyperparameter & Value \\
\midrule
Crossing clustering threshold & 64 px \\
Seed-edge neighborhood radius & 64 px \\
Maximum tracing nodes per direction & 8 \\
Resampled points per path & 6 \\
\bottomrule
\end{tabular}
\end{minipage}
\par\smallskip

\section{Overpass Structure Optimization}\label{sec:oso}
\subsection{Preference Data}\label{sec:oso_data}
Using the model checkpoint before OSO, we generate eight candidates per condition with different random seeds (\cref{fig:sup}). We manually select the best and worst candidates as a training preference pair based on agreement with the overpass roads' above--below ordering in the reference satellite image. If multiple candidates reproduce the correct ordering, ties are broken randomly. We construct 1,000 preference pairs.

\subsection{Hyperparameters}
\cref{tab:oso_settings} lists the OSO settings. The Gaussian scale $\rho$ in Eq.~(6) is defined in image pixels and converted to latent coordinates using the same downsampling factor as the crossing centers. With $\lambda_b=0.25$, the center-to-background weight ratio is $4{:}1$. The preference coefficient in Eq.~(8) is $\beta=200$.

\par\smallskip
\noindent\begin{minipage}{\linewidth}
\centering
\captionof{table}{OSO hyperparameters. Spatial scale is in image pixels.}
\label{tab:oso_settings}
\begin{tabular}{lr}
\toprule
Hyperparameter & Value \\
\midrule
Gaussian spatial scale $\rho$ & 64 px \\
Background weight $\lambda_b$ & 0.25 \\
Preference coefficient $\beta$ & 200 \\
% Candidates per condition & 8 \\
% Preference pairs & 1,000 \\
% Learning rate & $2\times10^{-5}$ \\
% Optimization steps & 1,000 \\
\bottomrule
\end{tabular}
\end{minipage}
\par\smallskip

\section{Evaluation Details}\label{sec:eval}
\noindent\textbf{APLS for generated images.}
We extract road graphs from generated images using SAM-Road++, trained on \textit{Global-Scale} for 150 epochs following its original training settings.
\endgroup

% Start the qualitative results on a separate, full-width page.
\clearpage
\onecolumn

\end{document}